\documentclass[conference]{IEEEtran}
\IEEEoverridecommandlockouts
\usepackage{cite}
\usepackage{url}
\usepackage{amsmath,amssymb,amsfonts}
\usepackage{algorithmic}
\usepackage{graphicx}
\usepackage{textcomp}
\usepackage{xcolor}
\usepackage{booktabs}
\usepackage{float}
\def\BibTeX{{\rm B\kern-.05em{\sc i\kern-.025em b}\kern-.08em
    T\kern-.1667em\lower.7ex\hbox{E}\kern-.125emX}}

\begin{document}
 
\title{Autonomous Archery with a Humanoid Robot}
\author{\IEEEauthorblockN{1\textsuperscript{st} Brooke Zita Vrbanic}
\IEEEauthorblockA{ \textit{School of Engineering and Computer Science} \\
\textit{Laurentian University} \\
935 Ramsey Lake Rd.\\
Sudbury, ON, P3E 2C6, Canada. \\
bvrbanic@laurentian.ca}
~\\
\and
\IEEEauthorblockN{2\textsuperscript{nd} MengCheng Lau}
\IEEEauthorblockA{\textit{School of Engineering and Computer Science} \\
\textit{Laurentian University} \\
935 Ramsey Lake Rd.\\
Sudbury, ON, P3E 2C6, Canada. \\
mclau@laurentian.ca}
*Corresponding author
~\\
}

\maketitle

\begin{abstract}
This paper presents the development and evaluation of an autonomous archery system for humanoid robots. The purpose of the project was to evaluate how effectively a humanoid robot can perform a precision sports task that requires coordinated biomechanics, reliable perception, and consistent autonomous decision-making. Archery was selected because it integrates key components of humanoid robotics, such as kinematics, balance, vision, and timing, within a single repeatable activity. The robot operated in ROS1 using Dynamixel actuators and a custom bow and arrow setup. A YOLOv9 vision system was implemented to detect the target in real time and provide accurate positions. The logic combined perception, planned alignment, predefined joint motion sequences, and time-based synchronisation for arrow release. All experiments were carried out physically in a controlled indoor environment. The robot, Polaris, was tested multiple times at varying target rotation speeds, and performance was evaluated through accuracy, repeatability, latency, and overall stability of the system. The results showed that Polaris could consistently hit the target at moderate rotation speeds, with performance decreasing as the target speed increased. The system demonstrated reliable integration of perception and motion control, with successful hits achieved. Key limitations included occasional actuator torque issues, vision latency after extended operation, and sensitivity to battery voltage during movement. Despite these constraints, the project achieved its primary objective of demonstrating that a humanoid robot can autonomously perform archery with measurable accuracy using lightweight control methods and real-time visual feedback.
\end{abstract}


\section{Introduction}

The ultimate goal for humanoid robots is to simulate human capabilities, not only in terms of intellectual capacity but also physical ability. Since the first humanoid robot was developed in the 1940s~\cite{kuanysh2024humanoid}, humanoid robotics has progressed significantly, with modern platforms now available for home and commercial use~\cite{1xtechneo}. Achieving human-adjacent performance requires advanced mechanical design, autonomous decision-making, and perception.

Sports provide a natural benchmark for evaluating these capabilities. In 1996, the first FIRA Robot World Cup was held~\cite{fira2024about}, creating an Olympic-style competition for autonomous robots. By using sports as benchmark challenges, these events assess both the precision and intelligence of robotic systems.

For this project, archery was selected as it effectively demonstrates physical accuracy while requiring autonomous perception and decision-making. To perform archery autonomously, a robot must integrate biomechanical precision, motion and balance control, real-time visual feedback, and decision-making under constraints. As a result, archery encompasses many of the core challenges in humanoid robotics, including kinematics, dynamics, perception, and control.~\cite{10415857}

This project utilised a humanoid robot called Polaris, an adult-sized platform with an aluminium frame and custom 3D-printed hands and feet. Polaris operates using the Robot Operating System 1 (ROS1) framework~\cite{robotisop3manual} and uses Dynamixel actuators~\cite{dynamixelmotors} for joint control. For vision, the robot was equipped with a YOLO-based object detection model to identify and track the target.~\cite{pottier2025modularobjectdetectionhumanoid} The bow was mounted to one hand, while the arrow was loaded and aligned in a fixed position for consistent release. All testing was performed physically rather than in simulation.

\begin{figure}[ht]
\centering
\includegraphics[width=1.0\columnwidth,angle=-90, trim=5.5cm 1cm 8.5cm 1cm,
    clip]{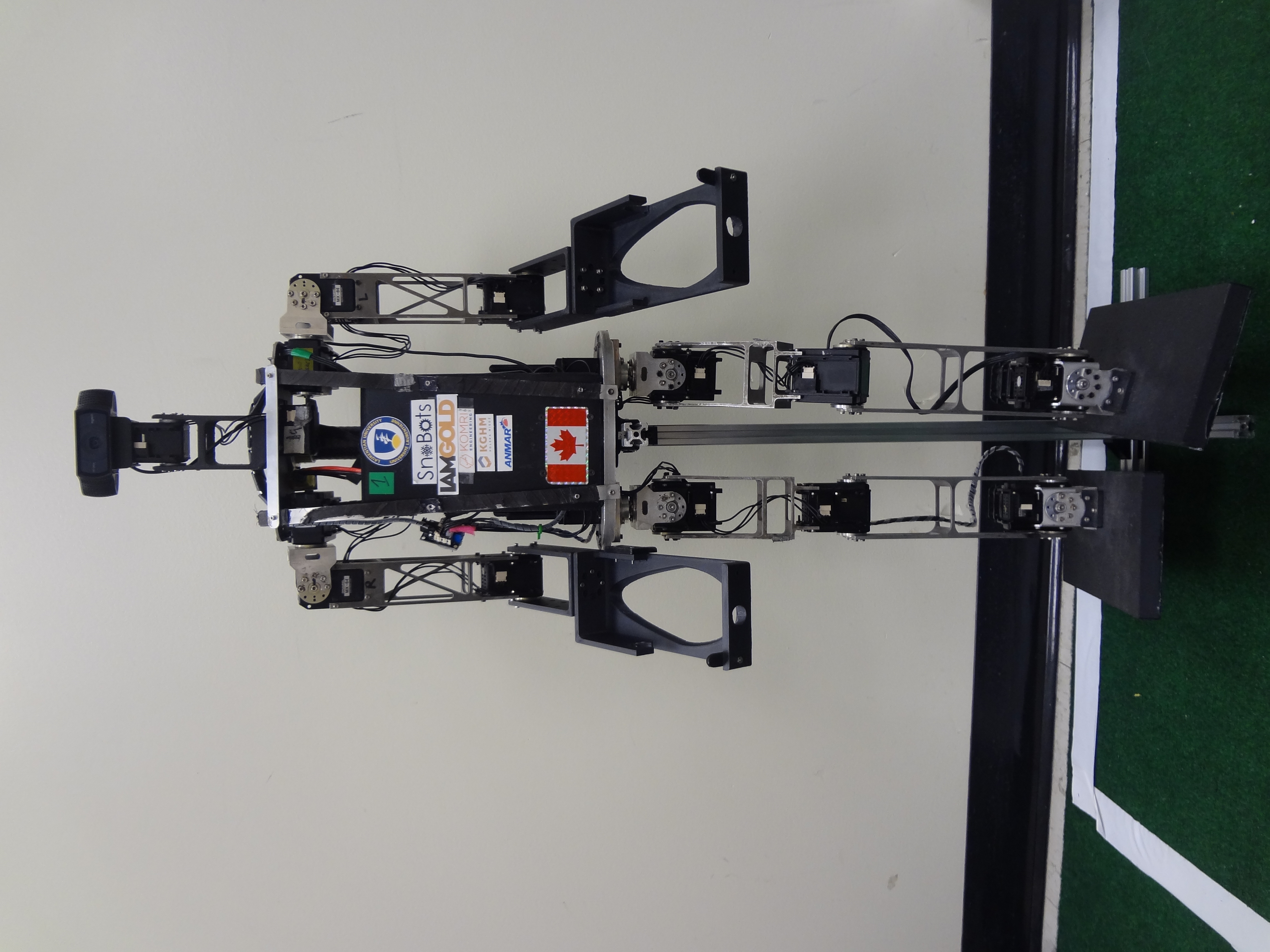}
\caption{Polaris the humanoid robot}
\label{fig:architecture}
\end{figure}

\section{Background}

Humanoid robotics aims to replicate human movement, perception, and decision-making through the integration of mechanical design, sensing, and control systems \cite{MechanicsHumanoid2020,Landsiedel04032017}. The field has applications ranging from industrial automation to hazardous environment operations, where robots can perform tasks that may be dangerous or physically demanding for humans \cite{tsagarakis2018walkman,Fitzpatrick2016}. Despite significant progress, reproducing human biomechanics remains challenging due to the large number of degrees of freedom involved and the difficulty of translating perception into coordinated action \cite{Saeedvand_Jafari_Aghdasi_Baltes_2019,enwiki:1322345715,10.3389/frai.2021.622364}. Humanoid platforms commonly rely on frameworks such as ROS1 and actuator systems such as Dynamixel servos to coordinate motion through feedback-based control architectures \cite{robotisop3manual,dynamixelmotors}. In this project, these technologies were implemented on Polaris.

Archery provides a useful benchmark for humanoid robotics performance because it combines perception, balance, precision control, and biomechanical coordination into a single task \cite{Tu_Lin_Li_Hung_Baltes_2020}. Previous research has explored robotic archery through competition frameworks and experimental studies focused on draw mechanics, aiming accuracy, and target perception \cite{Tu_Lin_Li_Hung_Baltes_2020,kormushev2010archery,Olympicbow}. However, much of this work has relied on stationary robotic arms or highly specialised systems rather than autonomous humanoid platforms operating under realistic competition conditions \cite{roboticsmeta2024humanoids}. As a result, research examining how humanoid robots integrate perception and motion control to perform archery autonomously remains limited.

To address this gap, this project combined ROS1-based motion control with YOLOv9 object detection for vision-based targeting \cite{ultralytics_yolov9,pottier2025modularobjectdetectionhumanoid}. Early colour-based approaches proved unreliable due to false detections, motivating the use of deep learning-based detection. Target coordinates were translated into aiming corrections, allowing Polaris to adjust its posture and arrow release direction in real time. Through iterative testing, the complete archery sequence, including drawing, stabilising, aiming, and releasing, was developed and evaluated to determine whether humanoid robots could achieve consistent and accurate performance within FIRA competition constraints.


\section{Methodology}

The methodology for this project followed an iterative, experiment-driven workflow that progressed from initial concept exploration to full autonomous trials on the humanoid robot Polaris. The objective was to develop a reliable autonomous archery system that combined perception, motion planning, and coordinated actuation.

The system was built using ROS1, Python, and C++, with perception, control, and motion execution running locally on a single computer. YOLOv9 operated within a virtual environment and provided a continuous stream of target detections, including bounding boxes and centre coordinates. These detections were used to guide alignment behaviour and trigger the arrow release sequence. Motion execution relied on predefined movement routines interfacing with the robot's PID control layer through ROS actions, allowing Polaris to rotate, draw the bow, stabilise, and release in a controlled manner.



\subsection{System Development and Design}

Several design iterations were explored before arriving at the final implementation. Early prototypes investigated triangulation and multi-point calculations to estimate the target's rotation origin. However, these approaches proved to be computationally expensive and sensitive to detection noise. The final design adopted a simpler strategy that used the lowest detected y-value from the YOLOv9 output to determine the target's bottom position and centre point. This reduced computational requirements while improving reliability. 

Throughout development, several trade-offs influenced design decisions. Increased robot motion complexity often reduced shot accuracy and overall stability, so the final system prioritised minimal movement and predictable behaviour. Servo strain was also considered, as holding the bow at full draw for extended periods increased the risk of excessive torque loading. To address this, the robot performed the draw action immediately before release.

The overall workflow followed these stages:

\begin{itemize}
\item Develop YOLOv9-based target detection and coordinate extraction.
\item Convert target coordinates into alignment and aiming corrections.
\item Design motion sequences for rotating, drawing, stabilising, and releasing.
\item Conduct repeated physical trials and record performance metrics.
\item Refine timing parameters and motion behaviour based on results.
\end{itemize}

Success criteria focused on stability, alignment consistency, ease of debugging, and operation within safe mechanical limits.

\subsubsection{Experimental Setup}

Testing was conducted in an indoor laboratory environment with hard flooring covered by a thin layer of synthetic grass, closely matching expected competition conditions. Lighting conditions remained consistent throughout testing to minimise perception variability. The target was positioned approximately three metres from the robot, while the robot's starting location varied along a one metre line perpendicular to the target to simulate different competition placements.

The experimental setup consisted of:

\begin{itemize}
\item \textbf{Location:} Indoor laboratory environment with stable lighting conditions.
\item \textbf{Distance:} Approximately three metres between the robot and target.
\item \textbf{Target:} Circular rotating target of consistent size and appearance.
\item \textbf{Hardware:} Custom lightweight bow and arrow mounted directly to the robot's arm.
\item \textbf{Trials:} Multiple trials conducted using different target rotation speeds and randomised robot starting positions.
\end{itemize}

A custom lightweight bow and arrow system was mounted directly to the robot's arm. Target speeds were selected to represent the range expected during competition, while robot placement was randomised between trials to evaluate robustness under varying conditions.

\begin{figure}[ht]
\centering
\includegraphics[width=1.0\columnwidth]{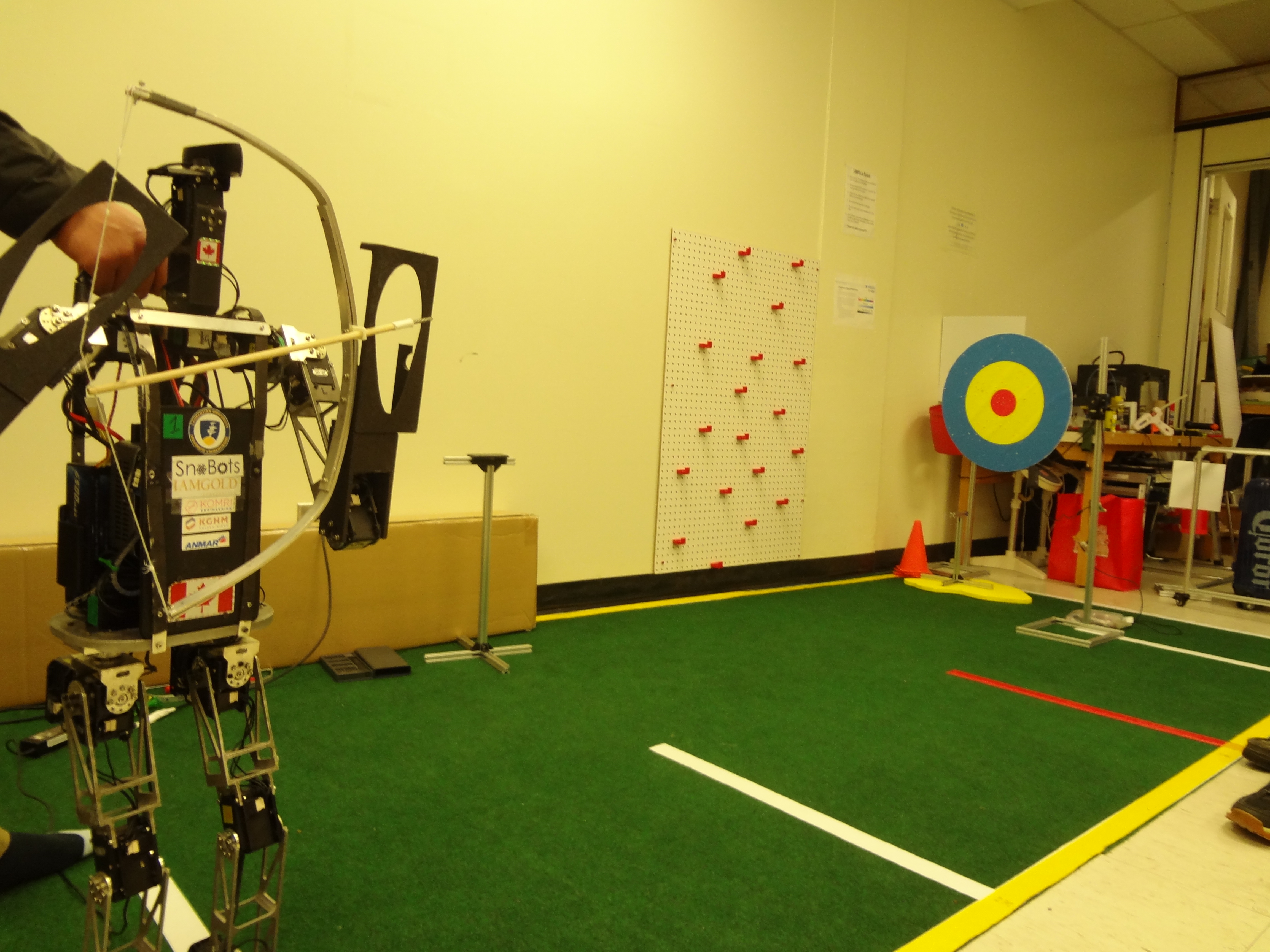}
\caption{Lab setup and Polaris drawing bow}
\label{fig:polaris_bow_drawn}
\end{figure}

\subsubsection{Safety Procedures}

Due to the use of projectile-based testing, several safety precautions were implemented. The target was positioned directly in front of a wall to contain missed shots, and laboratory doors remained closed during testing. Dynamixel servo torque limits were enforced to prevent mechanical damage, while motion speeds and draw strengths were restricted within software.

Although the system operated autonomously, a human operator remained present throughout testing and was prepared to immediately disable power if required.

\subsubsection{Data Collection and Evaluation}

Data collection focused on measuring shooting accuracy, system reliability, and overall autonomous performance. For each trial, battery voltage, shot execution time, release timing, and target impact location were recorded. Additional qualitative observations, including misfires, perception errors, and motion instability, were documented to assist with system refinement.

Performance was evaluated using both quantitative and qualitative measures:

\begin{itemize}
\item Impact location relative to the target centre.
\item Binary hit or miss classification.
\item Consistency across repeated trials.
\item Perception reliability and target tracking performance.
\item Mechanical stability throughout the shooting sequence.
\end{itemize}

ROS terminal logs provided additional insight into perception and control behaviour throughout testing. These logs were used to identify delays, timing mismatches, and inconsistencies in YOLOv9 detections. Combined with the physical shooting results, this information guided iterative improvements and served as the basis for evaluating the effectiveness of the autonomous archery system.

\section{Implementation}

\subsection{Hardware Architecture}

The hardware platform consisted of the humanoid robot Polaris. Polaris is an adult-sized humanoid constructed using an aluminium frame with custom 3D-printed hands and feet.

Dynamixel actuators are used for joint control and operate through the ROS1 framework. The bow was mounted directly to the robot's right hand using a rigid two-screw attachment, providing a repeatable mounting interface without requiring additional release mechanisms. Arrows were manually loaded into a fixed notch position before each trial to ensure consistent launch conditions. Polaris used a 43 cm bow with a 33 cm arrow. 

\begin{figure}[ht]
\centering
\includegraphics[width=1.0\columnwidth]{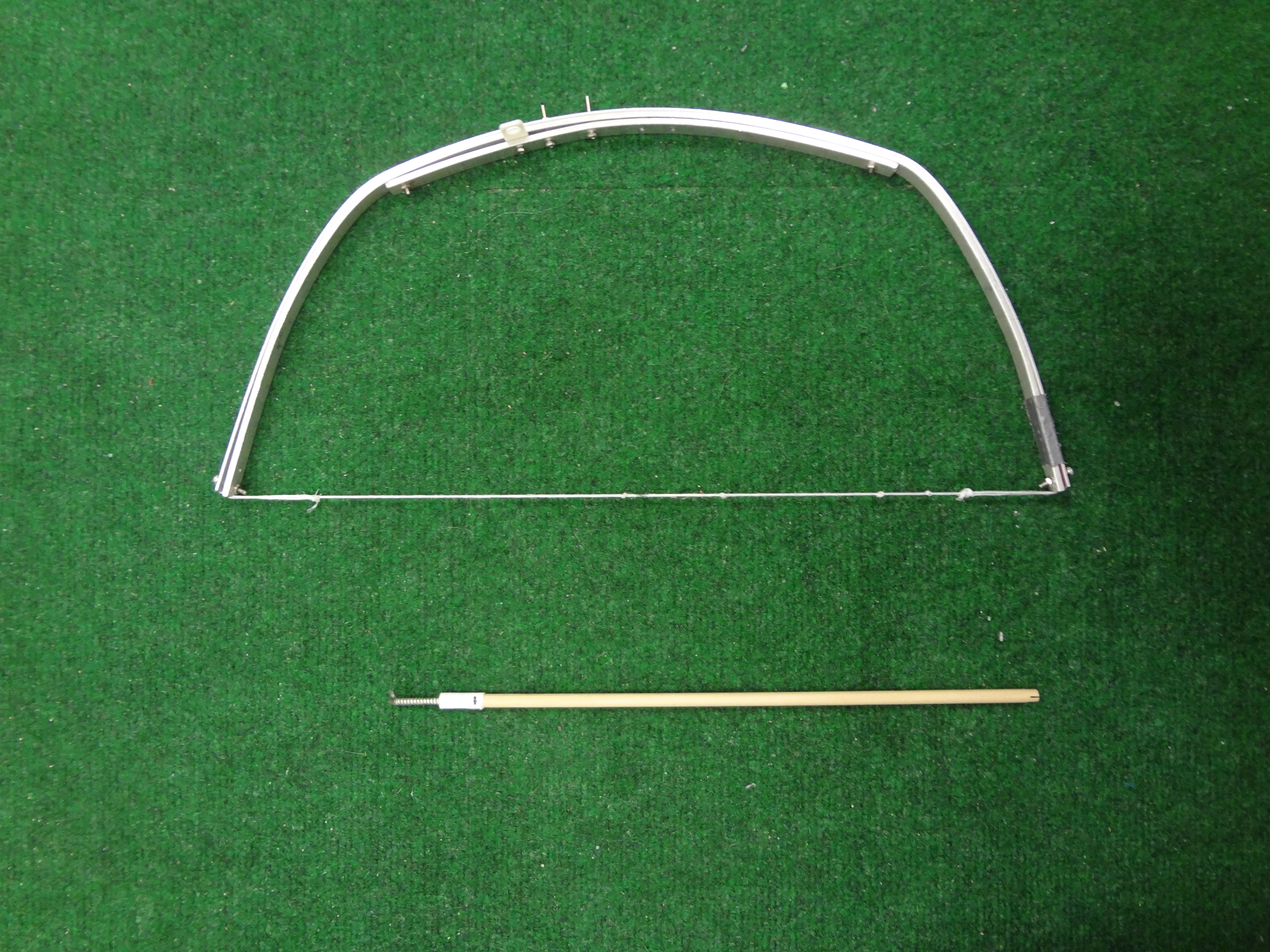}
\caption{Bow and Arrow used by Polaris}
\label{fig:bow_arrow}
\end{figure}

\subsection{Software Architecture}

The software system was implemented as a ROS1 node written in Python. The architecture consisted of three primary components:

\begin{enumerate}
\item YOLOv9 vision system for target detection and tracking.
\item Motion control system responsible for walking, actions, and actuator coordination.
\item Archery control system responsible for event logic, timing, and performance tracking.
\end{enumerate}

\begin{figure}
    \centering
    \includegraphics[width=\columnwidth]
    {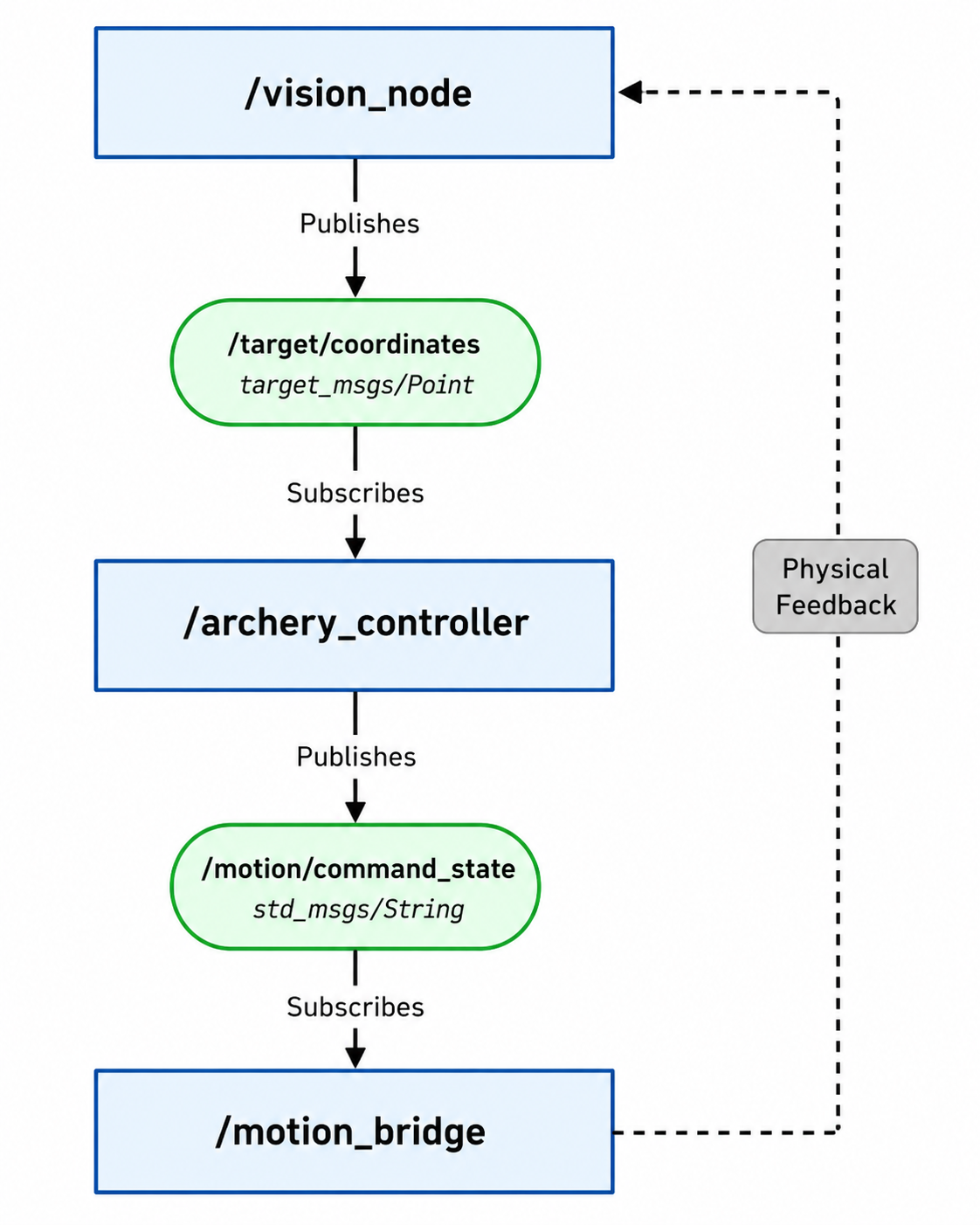}
    \caption{ROS1 communication architecture showing node interactions and topic-based message flow between perception, decision making, and motion control modules.}
    \label{fig:placeholder}
\end{figure}

The central implementation was contained within the archery\_yolo.py node. At startup, the node verifies the availability of required ROS services and perception modules before initialising the control interfaces. Once activated, the system enters autonomous operation and continuously executes the archery workflow.

\subsection{Motion Design}

Rather than generating trajectories programmatically, the project utilised the OP3 Action Editor framework to create and refine motion sequences directly on the robot. This approach simplified tuning and allowed physical behaviour to be adjusted without modifying the control software.

The motion creation process consisted of:

\begin{enumerate}
\item Positioning the robot in a safe initial configuration.
\item Defining joint target positions.
\item Creating motion frames and transition times.
\item Iteratively refining joint angles and timing parameters.
\item Saving the completed action sequence.
\end{enumerate}

Three primary actions were developed:

\begin{enumerate}
\item archery\_ready: Places the robot into a stable starting posture.
\item archery\_draw: Draws the bowstring to a predetermined position while remaining within safe torque limits.
\item archery\_release: Executes the release motion used to launch the arrow.
\end{enumerate}

These actions were executed through the ROS control interface and formed the basis of the shooting sequence.

\subsection{Archery State Machine}

The core behaviour of the system was implemented as a four-state finite state machine. This structure separated perception, alignment, preparation, and shooting into independent stages, simplifying debugging and parameter tuning.

The state machine consisted of:

\begin{itemize}
\item \textbf{DETECT}: Measures target motion and determines the lowest point of the target trajectory.
\item \textbf{ALIGN}: Adjusts the robot's orientation until the target reaches an acceptable alignment region.
\item \textbf{PREPARE}: Draws the bow and predicts the next firing opportunity based on the measured target rotation period.
\item \textbf{FIRE}: Executes the release action and records performance statistics.
\end{itemize}

Target detections provided by YOLOv9 were converted into centre coordinates using:

\[
x_c = x + \frac{w}{2}, \qquad y_c = y + \frac{h}{2}
\]

where $x$ and $y$ represent the bounding box origin and $w$ and $h$ represent its dimensions. These coordinates were used for both alignment and release timing calculations.

\subsection{System Integration and Execution Flow}

All components operated within a shared ROS workspace. During execution, the vision system continuously published target detections while the archery controller processed these detections and coordinated robot actions.

The execution sequence consisted of:

\begin{enumerate}
\item Start the YOLOv9 vision node.
\item Launch the archery controller.
\item Execute the archery\_ready action.
\item Run the DETECT, ALIGN, PREPARE, and FIRE sequence.
\item Record performance metrics and prepare for the next trial.
\end{enumerate}

This modular architecture allowed the perception, control, and motion systems to operate independently while remaining synchronised through ROS communication interfaces. The design also simplified iterative testing by allowing timing parameters and detection thresholds to be adjusted without modifying the underlying architecture.

\section{Experimental Setup}
A series of structured trials were conducted to evaluate autonomous archery performance across increasing difficulty levels. The tests were performed on the adult humanoid robot (Polaris). Each round corresponded to a different target rotation speed (indicated as target 30, 50, and 70), where higher numbers represent faster target rotation. All experiments were run indoors on carpeted flooring under fluorescent lighting. The bow and arrow used, as well as placement, remained consistent across rounds. The distance of the robot from the target was consistently three meters. However, to conform with FIRA competition rules, the robot had random placements within a one-meter box, perpendicular to the target. To ensure testing remained uniform, the robot battery charge was taken into account, and testing could only be carried out within a range of 16.7 to 16.3. Furthermore, since the YOLO vision node slows considerably (between 1-2 seconds) from real time after 800 detections, it was reset after each round was completed. This ensured that the FPS (Frames per second)  was always within the range of 23-27 FPS.

Three rounds were performed:
\begin{itemize}
    \item Round 1 — Target at 30 (slow rotation). This is 6.87 revolutions per minute (rpm).
    \item Round 2 — Target at 50 (medium rotation). This is 11.45 revolutions per minute (rpm).
    \item Round 3 — Target at 70 (fast rotation). This is 16.03 revolutions per minute (rpm).\footnote{Although there is no limit technically for rotation speed of the target in competition, it typically has never exceeded this speed historically.}
\end{itemize}

For each attempt, the following data were recorded:
Time to shoot, YOLO FPS, battery voltage, hit/miss classification, misfires, robot stability, and detection delays. These were used to analyse reliability with respect to mechanical performance, control timing, and perception latency. 

Finally, before the testing, we allotted a one-hour time period to have tuning/trial runs. This is permitted and encouraged in competition. This allowed for tuning timing variables, arrow selection and placement, and any other issues that could have occurred. 

\section{Experimental Results}

Table~\ref{tbl:accuracy} summarizes the hit and miss results obtained across the three testing rounds. Polaris achieved an accuracy of 80\% when the target rotated at a speed setting of 30 (6.87 rpm). Performance decreased to 60\% at a target speed setting of 50 (11.45 rpm). At the highest target speed setting of 70 (16.03 rpm), the robot failed to achieve any successful hits, resulting in an accuracy of 0\%. These results indicate that shooting performance deteriorated as target rotation speed increased.

\begin{table}[h!]
\centering
\caption{Accuracy per Trial per Round (1 = Hit, 0 = Miss)}
\begin{tabular}{c c c c}
\hline
\textbf{Attempt} & \textbf{Round 1} & \textbf{Round 2} & \textbf{Round 3} \\
\hline
1 & 0 & 0 & 0 \\
2 & 1 & 1 & 0 \\
3 & 1 & 1 & 0 \\
4 & 1 & 0 & 0 \\
5 & 1 & 1 & 0 \\
\hline
\end{tabular}
\label{tbl:accuracy}
\end{table}

Table~\ref{tab:archery_results} presents the detailed results collected during each experimental round. In addition to quantitative metrics such as shooting accuracy, battery voltage, and time to shoot, qualitative observations including premature releases, timing errors, and arrow misfires were recorded. These data provide further insight into the factors affecting system performance and help identify recurring failure modes and performance trends across different target rotation speeds. 

\begin{table}[h!]
\centering
\caption{Archery Trial Results for Polaris Across Three Rounds}
\renewcommand{\arraystretch}{1.4}
\resizebox{\columnwidth}{!}{
\begin{tabular}{|c|p{4cm}|p{4cm}|p{4cm}|}
\hline
\textbf{Attempt \#} & \textbf{Round 1} & \textbf{Round 2} & \textbf{Round 3} \\
\hline

1 &
Battery level: 16.7 \newline
Time to shoot: 45s \newline
Accuracy: Arrow misfire
&
Battery level: 16.3 \newline
Time to shoot: 27s \newline
Accuracy: Miss (too early)
&
Battery level: 16.7 \newline
Time to shoot: 35s \newline
Accuracy: Miss (arrow shot too early)
\\
\hline

2 &
Battery level: 16.4 \newline
Time to shoot: 34s \newline
Accuracy: Hit (Blue)
&
Battery level: 16.6 \newline
Time to shoot: 26s \newline
Accuracy: Hit (Yellow)
&
Battery level: 16.6 \newline
Time to shoot: 36s \newline
Accuracy: Miss (arrow shot too early)
\\
\hline

3 &
Battery level: 16.3 \newline
Time to shoot: 37s \newline
Accuracy: Hit (Yellow)
&
Battery level: 16.5 \newline
Time to shoot: 34s \newline
Accuracy: Miss (too early)
&
Battery level: 16.6 \newline
Time to shoot: 35s \newline
Accuracy: Miss (timing far off)
\\
\hline

4 &
Battery level: 16.3 \newline
Time to shoot: 41s \newline
Accuracy: Hit (Blue)
&
Battery level: 16.4 \newline
Time to shoot: 33s \newline
Accuracy: Hit (Blue)
&
Battery level: 16.4 \newline
Time to shoot: 32s \newline
Accuracy: Miss (timing far off)
\\
\hline

5 &
Battery level: 16.5 \newline
Time to shoot: 36s \newline
Accuracy: Hit (Blue)
&
Battery level: 16.4 \newline
Time to shoot: 27s \newline
Accuracy: Hit (Yellow)
&
Battery level: 16.3 \newline
Time to shoot: 30s \newline
Accuracy: Miss (timing far off)
\\
\hline

\end{tabular}
}

\label{tab:archery_results}
\end{table}

From this collected data, I constructed two graphs that allow for straightforward assessment of how certain factors impacted the performance of the event. This will all be reviewed in the following section. 

\begin{figure}[H] 
    \centering
    \includegraphics[width=1.0\columnwidth]{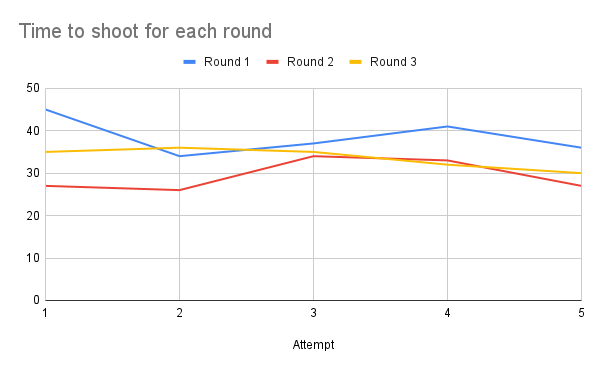}
    \caption{Time it took to shoot for each attempt.}
    \label{fig:time_to_shoot} 
\end{figure}

\begin{figure}[H] 
    \centering
    \includegraphics[width=1.0\columnwidth]{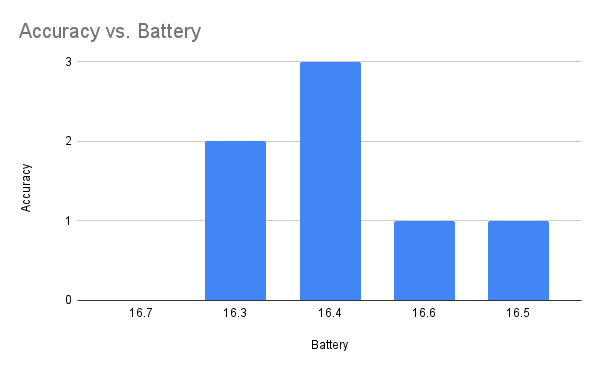}
    \caption{Accuracy (binary) vs. battery level.}
    \label{fig:accuracy_vs_battery} 
\end{figure}

\subsection{Discussion}

The results from all three rounds reveal clear trends in the robot's performance and provide insight into how timing accuracy, mechanical stability, perception latency, and battery voltage influenced overall shooting accuracy. As summarised in Table~\ref{tbl:accuracy}, Polaris achieved its best performance at the lower target rotation speeds of 6.87 rpm and 11.45 rpm, attaining accuracies of 80\% and 60\%, respectively. These results indicate that the perception and control framework was capable of reliably detecting, tracking, and engaging the target when the rotational speed remained within the operational limits of the system.

In contrast, performance deteriorated significantly at the highest target speed of 16.03 rpm, where no successful hits were recorded. Analysis of the experimental data suggests that this decline was primarily caused by two factors:

\begin{enumerate}
\item perception latency associated with the YOLOv9 detection pipeline, and
\item target rotation speeds exceeding the timing tolerance of the prediction and release mechanism.
\end{enumerate}

Together, these factors reduced the accuracy of target state estimation and disrupted the synchronisation between perception and arrow release, resulting in consistent timing errors during Round 3.

As noted during testing, the FPS remained within a range of 23-27 FPS. Despite this being more than enough for accurate performance for rotation speeds of 30 and 50, at 70 this was not enough. The main issue observed was that the target was typically not detected within the accepted threshold the first revolution it performed. It would need to perform another two to three revolutions to recognise it had been within that accepted bottom y-value threshold. Since the timing logic in the PREPARE state relies entirely on accurate revolution measurements and up-to-date bounding box detections, this latency caused the robot to release the arrow too early in every attempt in Round 3. This is due to the fact that the revolution times were often noted as twice or three times the length compared to real-life revolution times. Adjusting this threshold also did not assist in improving this issue, as it had to be increased with a large significance, which then left the real-time vs detected revolution times still heavily varied. The results show that the perception is the limiting factor once target speed increases.

Figure 5, which plots the time to shoot across rounds, reinforces this pattern. In Round 1 and Round 2, the time to shoot values remain fairly consistent between 26–45 seconds. These variations reflect small differences in alignment behaviour, but the overall pattern remains stable enough to support accurate firing. There is a slight noticeable difference in how times in Round 2 are faster. However, Round 3 shows a noticeable shift in timing consistency. Although the recorded time to shoot values (30–36 seconds) appear numerically similar to earlier rounds, the quality of those timings was compromised due to outdated perception data. With the earlier trend in decline in time to shoot, it would have made sense for round 3 to be the fastest. This is because the target detection stage should take only the amount of time for the target to complete 2 revolutions\footnote{First one to detect the lowest y-value, then the second to reach that lowest value again and note the revolution time}. In all Round 3 attempts, the shot sequence triggered at the wrong point in the target’s rotation cycle because the revolution time measurement was pulled from late and missed detections. Thus, timing alone does not indicate successful performance; the relationship between timing and perception accuracy is more critical.

Figure 6, which aggregated accuracy scores across battery levels, shows an interesting pattern. Though the battery level ranged only from 16.3 V to 16.7 V, clear differences emerged. Successful shots generally occurred at 16.3–16.5 V, whereas misfires and premature releases frequently occurred at the upper end of the range. The battery effect is subtle but consistent with known behaviour of Dynamixel servos: at higher voltage, servos can move slightly faster or more abruptly, which may cause timing mismatches during delicate operations like drawing and releasing. Meanwhile, at the lower end of the acceptable range (16.3–16.4 V), the servos behaved more predictably, resulting in smoother draws and fewer torque overloads. Although the voltage range is small, these results suggest that keeping Polaris within a mid-range, stable voltage band improves accuracy.

The failures in Round 3 demonstrate that the current implementation has limited robustness to increased target speed or prolonged perception load. This highlights the need for either a faster, more robust perception technique or a more adaptive timing model capable of compensating for detection latency.

Despite these limitations, the robot successfully completed the archery task under appropriate conditions, showing that even with simple fixed motion sequences and rule-based timing, high accuracy is achievable. The results emphasise the importance of synchronisation between perception and action in real-time humanoid sports tasks and provide a clear direction for future improvements.


\section{Conclusion}
This paper presented an autonomous archery system for the humanoid robot Polaris. By combining a YOLOv9 vision node with robot motion nodes and an event logic node, the platform achieved up to an 80\% accuracy rate under slow and moderate target rotation speeds during physical trials. 

Experimental data exposed clear boundaries in synchronisation and hardware stability. At high rotation speeds, perception latency directly compromised the state machine's predictive timing, leading to premature arrow releases. Additionally, minor voltage variations in the Dynamixel servos altered joint execution dynamics, suggesting that battery voltage can influence physical consistency and shot execution.

Overall, this project lays down the foundation for advancing humanoid robotics by proving that tight synchronisation between lightweight perception and fixed motion sequences can achieve measurable accuracy under realistic competition constraints.

\bibliographystyle{IEEEtran}
\bibliography{references}

\end{document}